\documentclass[letterpaper, 10 pt, conference]{ieeeconf}  %

\IEEEoverridecommandlockouts                              %

\usepackage{graphicx}  %
\usepackage{amsmath}   %
\usepackage{amssymb}   %
\usepackage{cite}      %
\usepackage{graphicx}
\usepackage{booktabs}
\usepackage{caption}
\usepackage{subcaption}
\usepackage{url}

\usepackage{letltxmacro}
\usepackage{colortbl}
\usepackage{multirow}
\usepackage{soul}
\usepackage{makecell}

\usepackage[most]{tcolorbox}
\usepackage{listings}
\usepackage{xcolor}

\definecolor{promptbg}{RGB}{245,245,245}
\definecolor{promptframe}{RGB}{90,90,90}

\lstdefinestyle{prompt}{
  basicstyle=\fontfamily{pcr}\selectfont\footnotesize,
  breaklines=true, breakatwhitespace=true,
  columns=fullflexible, keepspaces=true,
  showstringspaces=false,
  breakindent=0pt, postbreak={},
  aboveskip=0pt, belowskip=0pt,
  moredelim=[is][\bfseries]{**}{**},
}

\newtcblisting[auto counter]{promptbox}[2][]{%
  enhanced, breakable, listing only,
  colback=promptbg, colframe=promptframe,
  boxrule=0.5pt, arc=1pt,
  left=3pt, right=3pt, top=2pt, bottom=2pt,
  fonttitle=\footnotesize\bfseries,
  coltitle=white, colbacktitle=promptframe,
  title={Prompt~\thetcbcounter: #2},
  #1,
  listing style=prompt,
}

\usepackage{tcolorbox}  %
\usepackage{color,xcolor}
\definecolor{citecolor}{HTML}{0071bc}
\definecolor{mydarkblue}{rgb}{0,0.08,1}
\definecolor{mydarkgreen}{rgb}{0.02,0.6,0.02}
\definecolor{mydarkred}{rgb}{0.8,0.02,0.02}
\definecolor{mydarkorange}{rgb}{0.40,0.2,0.02}
\definecolor{mypurple}{RGB}{111,0,255}
\definecolor{myred}{rgb}{1.0,0.0,0.0}
\definecolor{mygold}{rgb}{0.75,0.6,0.12}
\definecolor{mydarkgray}{rgb}{0.66, 0.66, 0.66}

\definecolor{darkblue}{rgb}{0,0.08,1}
\definecolor{darkgreen}{rgb}{0.02,0.6,0.02}
\definecolor{darkred}{rgb}{0.8,0.02,0.02}
\definecolor{darkorange}{rgb}{0.40,0.2,0.02}
\definecolor{darkpurple}{RGB}{111,0,255}

\newcommand{\todocite}[1]{{\color{blue}{[citation needed]}}}

\usepackage[normalem]{ulem}  %
\definecolor{claudepurple}{RGB}{128,0,192}

\ExplSyntaxOn
\seq_new:N \l__claude_paragraphs_seq
\NewDocumentCommand{\claudedelete}{+m}
  {
    \group_begin:
    \color{claudepurple}
    \seq_set_split:Nnn \l__claude_paragraphs_seq { \par } {#1}
    \seq_remove_all:Nn \l__claude_paragraphs_seq { }
    \seq_set_map:NNn \l__claude_paragraphs_seq \l__claude_paragraphs_seq
      { \sout {##1} }
    \seq_use:Nn \l__claude_paragraphs_seq { \par }
    \group_end:
  }
\ExplSyntaxOff

\definecolor{purple}{RGB}{160, 32, 240}
\definecolor{washblue}{RGB}{186, 224, 228}
\definecolor{sky}{RGB}{128, 128, 128}
\definecolor{seagreen}{RGB}{60, 179, 113}
\definecolor{building}{RGB}{128, 0, 0}
\definecolor{road}{RGB}{128, 64, 128}
\definecolor{sidewalk}{RGB}{0, 0, 192}
\definecolor{fence}{RGB}{64, 64, 128}
\definecolor{vegetation}{RGB}{128, 128, 0}
\definecolor{car}{RGB}{64, 0, 128}
\definecolor{sign}{RGB}{192, 128, 128}
\definecolor{pedestrian}{RGB}{64, 64, 0}
\definecolor{cyclist}{RGB}{0, 128, 192}

\def\be {\begin{equation}}
\def\ee {\end{equation}}
\def\beas {\begin{eqnarray*}}
\def\eeas {\end{eqnarray*}}
\def\bea {\begin{eqnarray}}
\def\eea {\end{eqnarray}}
\def\bes {\begin{equation*}}
\def\ees {\end{equation*}}

\usepackage{amssymb}%
\usepackage{pifont}%

\makeatletter
\usepackage{xspace}
\def\@onedot{\ifx\@let@token.\else.\null\fi\xspace}
\DeclareRobustCommand\onedot{\futurelet\@let@token\@onedot}

\makeatother

\definecolor{gold}{RGB}{247, 228, 160}    %
\definecolor{silver}{RGB}{222, 222, 222}  %
\definecolor{bronze}{RGB}{229, 189, 160}  %

\title{\LARGE \bf
LidarCity: LiDAR Simulation in a Procedurally Generated World 
}

\author{Anastasiia Lelekova*$^{1}$, Alexandra Ovsyannikova*$^{2}$,  Anastasiia Leskova*$^{3}$, Daniil Baryshev*$^{4}$,\\Maksim Petukhov$^{5}$, Boris Kovalenko$^{6}$, Vlas Zyrianov$^{7}$%
\thanks{* Denotes equal contribution, author order was randomly selected}
\thanks{$^{1}$$^{2}$$^{3}$Anastasiia Lelekova, Alexandra Ovsyannikova, and Anastasiia Leskova are with the Higher School of Economics
        {\tt\small \{aslelekova, aiovsiannikova, aeleskova\}@edu.hse.ru}}%
\thanks{$^{4}$Daniil Baryshev is with the Higher School of Economics in Saint Petersburg
        {\tt\small dvbaryshev@edu.hse.ru}}%
\thanks{$^{5}$$^{6}$$^{7}$Maksim Petukhov, Boris Kovalenko, and Vlas Zyrianov are with Yandex
        {\tt\small \{m-petuhov, talematros, vlas-zyrianov\}@yandex-team.ru}}%
}

\begin{document}

\maketitle
\thispagestyle{empty}
\pagestyle{empty}

\begin{abstract}

We present LidarCity, a novel approach for LiDAR generation that harnesses frontier LLMs to automatically construct procedural simulators. Existing approaches to LiDAR generation typically rely on end-to-end generative models, which require large training budgets, extensive tuning, and have unclear failure modes. In contrast, LidarCity uses LLM agents to tune a procedural generator, which then creates new scenes without any further LLM inference. Our approach mimics how humans build simulators: (1) real driving sequences are reconstructed as 3D scenes, (2) high-quality assets are extracted from these reconstructions, and (3) the procedural generator is automatically tuned for each region. To produce a LiDAR scan, we generate a static scene with the tuned procedural model, insert animated dynamic assets, and perform raycasting. We validate our results on the KITTI-360 and Waymo Open datasets and demonstrate that our approach achieves competitive results while being significantly faster at inference time and using less than 4\% of the training data. Our source code and video visualizations are available at \url{https://zyrianov.org/lidarcity}.

\end{abstract}

\section{INTRODUCTION}

\begin{figure*}[t]
    \centering
    \includegraphics[width=\textwidth]{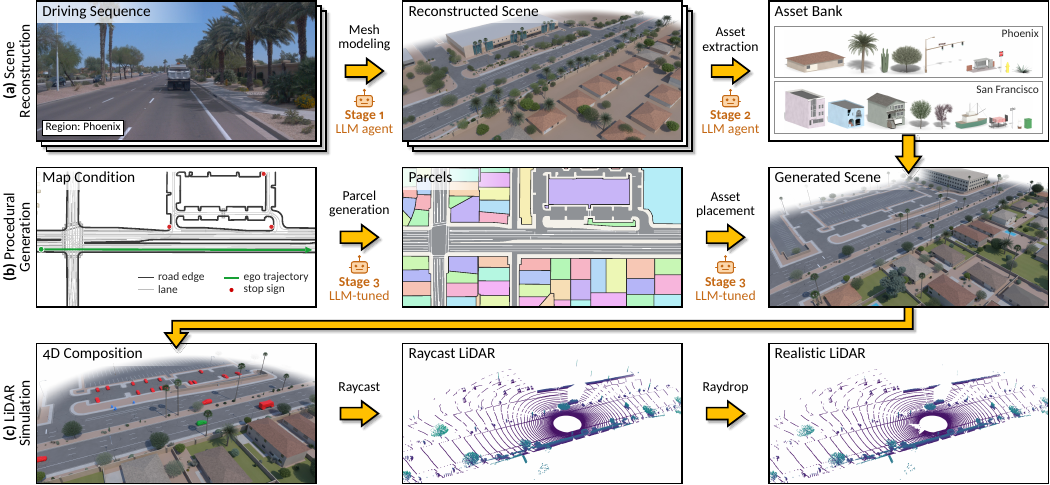}
    \caption{Our system utilizes LLMs to automatically build a city procedural generator similarly to how a human would do it. (a) First, we use LLMs to reconstruct individual driving sequences using Blender and group individual assets by city. (b) Next, we use an LLM to automatically tune parcel generation \cite{parcel} and asset placement to match the scene distribution. (c) Once the procedural model is tuned, LLM inference is no longer needed. A static scene is directly created from a map, as in (b), and we compose the scene with dynamic assets to form a 4D scene, perform raycasting within it, and apply a raydrop mask to simulate raydrop \cite{lidarsim} \cite{lidardm}.}
    \label{fig:mainfig}
\end{figure*}

Modern data-driven computer vision and self driving approaches widely depend on synthetic data. In self-driving, synthetic data helps solve the long-tail problem by augmenting rare cases with simulated scenarios. LiDAR remains a critical sensor in robotics and self-driving applications. However, efficiently generating, high-quality, novel synthetic LiDAR data remains an open problem. The earliest approaches to LiDAR generation relied on raycasting within self-driving simulators built from handcrafted assets \cite{dosovitskiy2017carla, cabon2020vkitti2, gaidon2016virtual}. The primary limitation of these simulators is their lack of diversity. Each scene needs to be built by hand by technical artists, which requires extensive manual work. As a result, scenes are limited in quantity and are expensive to produce. Reconstruction-based techniques \cite{lidarsim}, including neural fields \cite{lidarnerf, nfl, unisim, nerflidar, dynfl, lidar4d, neurad} and Gaussian splatting \cite{gslidar, lidarrt, splatad}, attempt to address this limitation by automatically reconstructing scenes for simulation. However, these approaches struggle with novel views, especially in unseen areas, and the simulated environments are limited to real-world areas where data has been collected. 

As a remedy to this, generative modeling has been proposed as an approach for synthetic LiDAR data generation \cite{lidargen, r2dm, lidm, r2flow, ultralidar, lidardm}. LiDAR generative models are scalable because they can generate novel scans from areas that may not exist and do not require manually modeling scenes. However, they are expensive to develop, train, and operate; require retraining in new domains; and have unclear failure modes.

To alleviate these problems, we propose to use procedural generation to create scenes algorithmically without requiring neural network evaluations. Historically, building a realistic procedural generation model was infeasible due to the high effort required to tune procedural generation approaches. However, frontier LLMs have recently seen significant improvements in spatial reasoning and 3D modeling tasks \cite{agentreconarena}. %

We present LidarCity, an approach for exploiting frontier LLMs to automatically craft realistic and diverse 3D scenes using procedural modeling for use in map-conditioned LiDAR sequence generation. To our knowledge, this is the first work that uses inverse procedural modeling and LLMs for the task of LiDAR generation. 

We designed our approach by replicating the process a team of developers would use to build a simulator. At the core of our approach is a harness which (1) aids in reproducibility by providing standardized prompts at each stage, (2) provides a shared set of library functionality, and (3) helps manage the three individual stages of the process. The first stage is reconstruction. The given driving sequences are reconstructed through mesh modeling to acquire individual per-region assets (e.g., Phoenix would have cactuses and suburban houses; San Francisco would have Victorian townhouses). To ensure the modeled mesh is faithful and scale-accurate, the harness provides metrics and code to evaluate depth and RGB error against the ground truth driving sequence. The second stage is asset extraction, which collects assets from each reconstructed scene into one library per region. The third stage is generator tuning. Once all the assets are collected, a procedural parcel-based city generation algorithm \cite{parcel} is tuned to match the statistics of a specific region. Once the three stages are done and the procedural generation algorithm is tuned, LidarCity works algorithmically without needing neural network evaluations or LLM inference.

The tuned procedural generation algorithm creates realistic static scenes based on a given BEV road layout. We follow LidarDM \cite{lidardm} and compose our static scene with dynamic objects from an object bank. We then animate the scene and perform raycasting within it to obtain our synthetic LiDAR data. 

\section{RELATED WORK}\label{sec:related}

\subsection{Procedural Generation} Procedural generation is an algorithmic technique for generating data with randomness. The L-System \cite{lsystem} was the foundational work in the field and was originally designed to model the development of algae at a cellular level. Shape grammars allow generating shapes \cite{stiny1971shape}. Noise has been used to generate 3D terrain \cite{fournier1982stochastic, perlin1985image, musgrave1989eroded}. Since then, procedural generation was expanded to support easily modeling trees \cite{speedtree, weber1995creation}, building generation \cite{wonka2003instant, muller2006procedural}, city generation \cite{parcel,parish2001procedural}, environment generation in video games \cite{minecraft, nomanssky}, 2D RL environments \cite{cobbe2020leveraging}, synthetic data generation for training vision models \cite{infinigen2023infinite, infinigen2024indoors, tobin2017domain}, and synthetic robotics environments \cite{agrigen, deitke2022procthor}. Inverse procedural modeling attempts to reconstruct a procedural model from a given set of data. This has been applied to building facades \cite{martinovic2013bayesian,wu2014inverse}, crop fields \cite{zhai2026cropcraft}, plants \cite{stava2014inverse,guo2020realistic,li2021learning,
li2024svdtree}, and self-driving environments \cite{kar2019metasim}. 

\subsection{Lidar Generation}

Earlier works in LiDAR Generation focused on single frame LiDAR Generation using the range-image representation with techniques such as VAE \cite{caccia}, GANs \cite{dustyv2}, and diffusion \cite{lidargen, r2dm, r2flow, lidm, rangeldm}. Ultralidar \cite{ultralidar} replaced the range image representation with voxel grids. LidarDM \cite{lidardm} used 4D static/dynamic decomposition and introduced LiDAR sequence generation. The latest approaches utilize autoregressive generation to generate LiDAR sequences \cite{zhou2025lagen, wang2026sensor2sensor, liang2026lidarcrafter, che2026lidarverse}.

\subsection{LLMs for Vision and Robotics}

Previous works have investigated various aspects of this project. LLMs have been utilized for generating room layouts \cite{yang2024holodeck}, cities \cite{cityx, imagineacity}, and outdoor environments \cite{zhou2025scenex, sun2025threedgpt, hu2024scenecraft}. Pixel Code Policy \cite{pixelcode} has previously utilized LLM knowledge by asking LLMs to build Python scripts that solve tasks directly without training neural networks. Our approach follows a similar philosophy, where we replace a learning approach (generative modeling) with a simpler LLM-tuned algorithm (procedural modeling). 

\section{METHOD}

\begin{figure*}[t]
  \centering
  \includegraphics[width=0.8\textwidth]{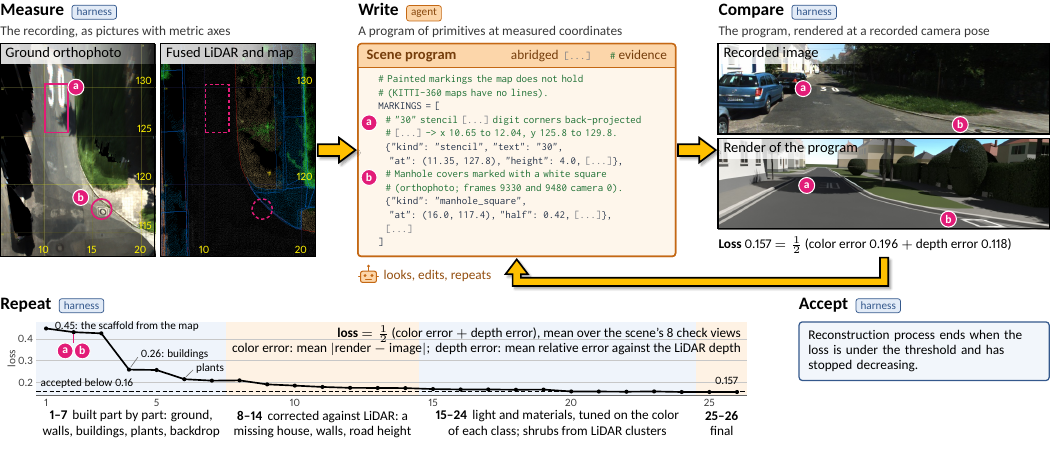}
  \caption{
  \textbf{Reconstruction Stage Algorithm.} Before procedural modeling, we first reconstruct given driving sequences directly by modeling meshes with LLMs. Our harness provides tools for reprojection and processing lidar, rendering, and evaluating accuracy. The LLM agent edits its reconstruction until it passes a minimum threshold (defined as the average between an RGB error and a depth error). This prevents the agent from producing poor reconstructions or attempting to reconstruct at too high of a detail.}
  \label{fig:harness}
\end{figure*}

Our goal is to create realistic, physically plausible, and temporally consistent LiDAR. To achieve this, our method has two phases: LLM-based inverse procedural modeling and procedural model inference. 

In the first \emph{phase}, to build the scene generator, we run three stages: scene reconstruction (Sec.~\ref{sec:recon}), asset extraction (Sec.~\ref{sec:asset_extraction}), and procedural model tuning (Sec.~\ref{sec:procgen}). Each stage is performed by individually called LLM agents within a \emph{harness} which contains template prompts for each stage, deterministic tools, and verification scripts. Operations that are shared across scenes and datasets (LiDAR aggregation, rendering, evaluation, and shared procedural modeling code) are implemented as tools. Agents handle everything that can not be encoded as an algorithm: notably scene modeling and extracting the style that characterizes a city/region.

The second \emph{phase} is procedural model inference. This phase does not require the use of an LLM. To generate LiDAR, the procedural model turns a map into a static scene, composes the static scene with animated dynamic objects (Sec.~\ref{sec:dynamic_objects}), and performs raycasting (Sec.~\ref{sec:raydrop}).

\subsection{Problem Formulation}\label{sec:formulation}

Formally, given a vectorized road map $\mathcal{M} = \{(c_k, V_k)\}_{k=1}^{K}$ of $K$ typed 3D point sequences (where $c_k$ stores the class and $V_k \in \mathbb{R}^{n_k\times3}$  is an ordered list of points, which encodes either a polyline or a polygon), sensor ego poses $\xi_{1:T}$, and the 3D bounding boxes $\mathcal{B}_{1:T}$ of traffic participants, our goal is to generate a LiDAR point cloud sequence $\mathbf{x}_{1:T}$, with each $\mathbf{x}_i \in \mathbb{R}^{N\times3}$ being a point cloud that matches the provided layout and stylistically resembles a region $r$. 

We generate the LiDAR scans by performing raycasting within our composed static scene and dynamic objects. 
\begin{align}
  \mathcal{S} &= f\big(\mathcal{M}, z;\, \mathcal{A}_r, \theta_r\big), \label{eq:generator}\\
  \mathbf{x}_t &= h\big(\mathcal{S}, \mathcal{B}_t, \xi_t;\, \mathcal{A}_{\mathrm{dyn}}\big). \label{eq:sensor}
\end{align}

The procedural generator $f$ is shared by all regions and is implemented algorithmically, with no neural-networks, following the parcel-based city generation algorithm \cite{parcel}.  $\mathcal{A}_r$ is a collection of labeled region-specific 3D colored mesh assets, stored as meshes. $\theta_r$ is the set of region-specific parameters for the procedural generator. $z$ is a random seed. 
LLM agents automatically generate the assets $\mathcal{A}_r$ and tune the parameters of procedural generation $\theta_r$ based on a provided driving sequence $\mathcal{D}_r$ recorded in $r$, each containing camera images, LiDAR scans, 3D bounding boxes, ego poses, camera calibrations, and an HD map. 

The sensor model $h$ takes as input the generated static mesh $\mathcal{S}$; $\mathcal{B}_t = \{(c_j, \mathbf{b}_j)\}_{j}$, which holds a class $c_j$ (vehicle, pedestrian, or cyclist) and a 3D bounding box $\mathbf{b}_j\in\mathbb{R}^6$ for each actor $j$ present in frame $t$; the LiDAR sensor pose $\xi_t \in SE(3)$; and the dynamic assets bank $\mathcal{A}_{\mathrm{dyn}}$ (Sec.~\ref{sec:dynamic_objects}), which is shared by all regions. $h$ applies a raydrop mask and returns the LiDAR reading $\mathbf{x}_t$ at time $t$.

\subsection{Data Processing}\label{sec:preprocessing}

\begin{figure*}[t]
  \centering
  \includegraphics[width=0.8\textwidth]{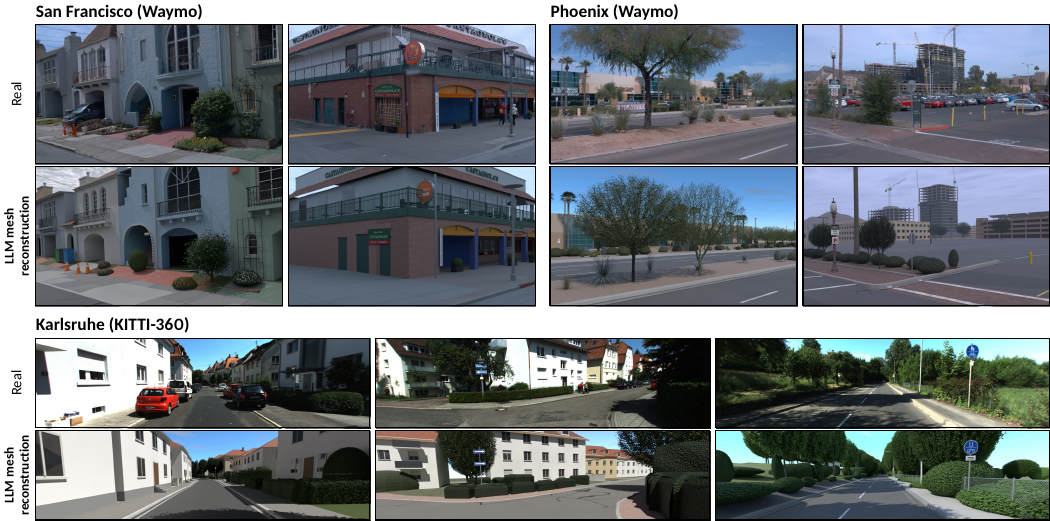}
  \caption{\textbf{Reconstruction Quality} Each pair contains a ground truth camera image (above) and the reconstructed mesh (below). During the reconstruction stage we model only the static scene elements, and do not model the dynamic elements such as pedestrians and cars.}
  \label{fig:recon}
\end{figure*}

Before running our agents, we first process our datasets (Waymo and KITTI) into a shared format so that it can be used by our shared harness code. 

\subsubsection{Vector Map}
We use seven classes from Waymo's maps: road edges, centerlines, lane markings, crosswalks, driveways, stop signs, and speed bumps. KITTI-360 does not provide road polylines, so we extract road polylines from the 3D bounding box annotations following py123D \cite{py123d}. These derived maps contain road edges and roads, sidewalk, and driveway polygons, with no lanes or markings.

\subsubsection{Region} Two cities with similar HD maps can look nothing alike. Generating realistic LiDAR requires understanding the type of area you are in: whether it is rural, suburban, or in a crowded city. For this reason, we group each sequence by the region in which it was collected. We define the region based on the city in which the driving sequence was collected. KITTI-360 \cite{kitti360} was collected in Karlsruhe, so we have only one collection of assets and one set of configurations for KITTI-360 procedural generation. Waymo Open Perception \cite{waymo} was collected in several regions, but the dataset only tags Phoenix and San Francisco sequences, so we have two collections of assets and one set of configurations for Waymo procedural generation. 

\subsection{Static Scene Reconstruction}\label{sec:recon}

\begin{figure}[t]
  \centering
  \includegraphics[width=0.8\columnwidth]{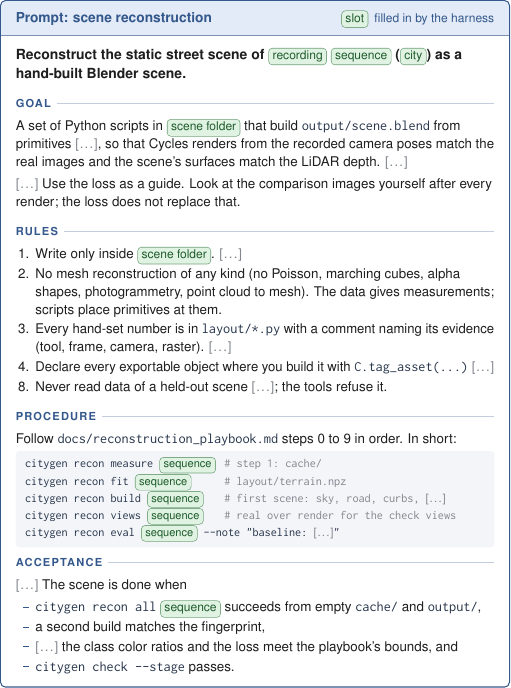}
  \caption{\textbf{The reconstruction prompt, abridged.} The text shown acts as a template for the reconstruction prompt given to the agent. The harness replaces the green blocks with specific sequence id, region, etc. The [\ldots] marks omitted text.}
  \label{fig:prompt_recon}
\end{figure}

The first stage is scene reconstruction. The agent is instructed to reconstruct a scene from a set of rules. To improve reproducibility, we use a prompt template which is shown in Fig. \ref{fig:prompt_recon}. The prompt explicitly states to reconstruct the scene without dynamic objects: vehicles, pedestrians, and cyclists are not modeled (they are re-added during the simulation step from an asset bank). We choose 3D meshes as the representation for our 3D scenes for their rendering and raycasting efficiency, compatibility with tools, and support from frontier models, which have demonstrated tremendous ability in 3D mesh modeling \cite{arc3d}. Within the prompt, we explicitly tell the AI agent to create meshes and not attempt to reconstruct the scene with other approaches, such as mesh reconstruction \cite{nksr} \cite{poissonrecon}, which weld distinct parts into a single mesh. We demonstrate the agent's reconstruction quality in Fig. \ref{fig:recon}. 

\subsection{Asset Extraction}\label{sec:asset_extraction}

During the reconstruction step, each asset is tagged as an asset with its type. A deterministic script extracts these assets. Nevertheless, we have an explicit agentic asset extraction step as an additional verification step to (1) check unmarked objects, (2) verify that the specific asset is reusable in the procedural modeling step, and (3) check that it is in a well structured form, is aligned to the ground, its front faces the correct axis, and doesn't have any extraneous meshes added to it. Fig. \ref{fig:mainfig} contains a visualization of a subset of our asset bank. 

\subsection{Procedural City Modeling}
\label{sec:procgen}

\begin{figure}[t]
  \centering
  \includegraphics[width=0.8\columnwidth]{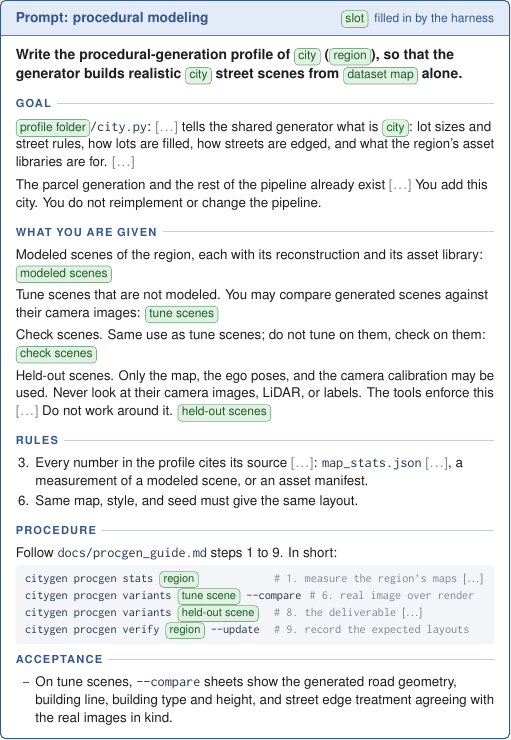}
  \caption{\textbf{The procedural modeling prompt, abridged.} The text shown acts as a template for the reconstruction prompt given to the agent. The procedural generation code exists as part of the harness, the goal of the agent is to tune arguments to match the specific region we want to model. The harness replaces the green blocks with specific sequence id, region, etc. The [\ldots] marks omitted text.}
  \label{fig:prompt_procgen}
\end{figure}

\begin{figure*}[t]
  \centering
  \includegraphics[width=0.8\textwidth]{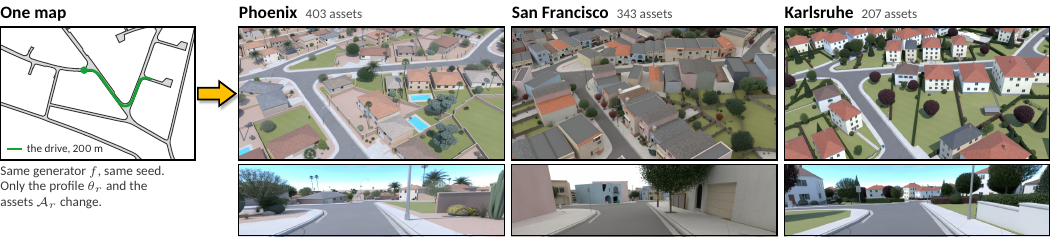}
  \caption{
  \textbf{Map style transfer.} We choose a random map of Karlsruhe from the KITTI-360 test set and run it using our Phoenix, San Francisco, and Karlsruhe procedural generators. CityGen is able to generate realistic cities that match a given region.}
  \label{fig:profile}
\end{figure*}

\begin{figure*}[t]
  \centering
  \includegraphics[width=0.8\textwidth]{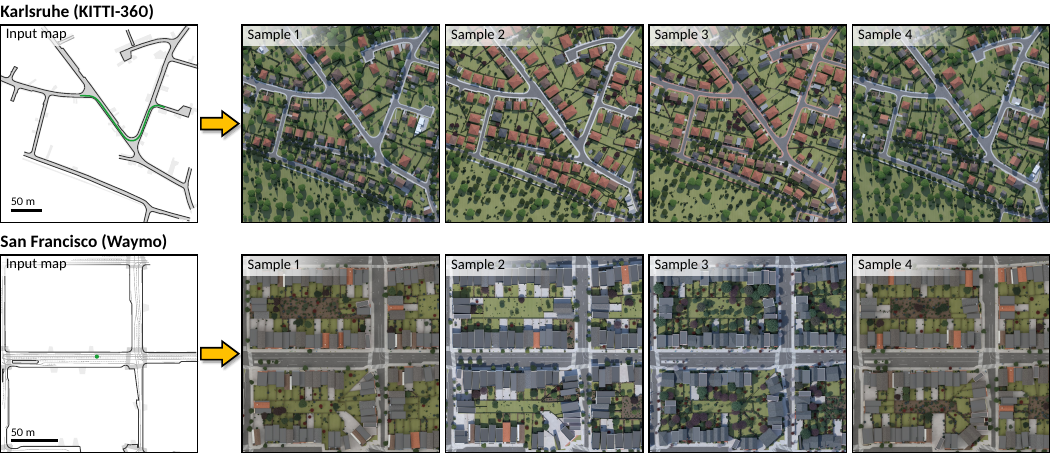}
  \caption{\textbf{Generation Diversity.} For a given map input, LidarCity can generate a variety of diverse scenes.}
  \label{fig:samples}
\end{figure*}

The third stage is procedural city modeling. We utilize the Vanegas et al. parcel generation algorithm \cite{parcel} for generating cities from road layouts. The algorithm is part of the harness and doesn't change between datasets/regions. 

\subsubsection{Generation Config}
To perform this process, the parcel algorithm takes a configuration $\theta_r$ which contains per-road class configuration. The road class is defined by the type of road in the area, typically a speed limit (e.g., in the U.S. 30mph residential streets typically service individual house plots and 45mph arterial roads service larger commercial plots). The specific road types to define are assigned by the agent during this stage. For each road type the following parameters from \cite{parcel} are tuned: area bounds $(A_{\min}, A_{\max})$, bounds on its width along the street $(W_{\min}, W_{\max})$, split irregularity $\omega\in[0,1]$, and maximum parcel depth $d_\texttt{offset}$. We also introduce three new arguments that aid with modeling: right of way inset distance, the road type, and thresholds to determine the road type (speed limit for Waymo and road width for KITTI-360).

\subsubsection{Generation Algorithm}
During inference, LidarCity is given an HD map as input. First, the class of road is inferred based on thresholds defined in the config. The inference method depends on the dataset: the speed limit is used in Waymo and the width of the road is used in KITTI-360. The road type determines the specific configuration for parcel generation. 

The individual road boundaries cut the territory into blocks. Each block is cut into parcels by creating slices perpendicular to the road. The width of the parcels are drawn from a normal distribution with mean $(W_{\min}+W_{\max})/2$ and variance $3\omega$. The maximum parcel depth $d_\texttt{offset}$ defines how far a parcel extends. This algorithm can produce malformed plots at road intersections and edges, so additional post-processing steps are added to fix this \cite{parcel}. Once the parcels are created, a stochastic program with asset placement rules fills the parcels with sidewalks, streetlights, trees, etc. Additionally, the road right-of-way is handled based on the right-of-way inset distance. 

\subsubsection{Agent Tuning}
However, this procedural generation algorithm is general and requires per-city tuning. Tuned city values are stored in a per-city configuration $\theta_r$. Typically, procedural generation arguments would need to be manually tweaked. In our approach, we directly prompt the agent to generate a configuration using the prompt shown in Fig. \ref{fig:prompt_procgen}. 

\begin{table}[t]
 \setlength{\tabcolsep}{2pt}
 \footnotesize\centering
 \caption{
 \textbf{KITTI-360 unconditional generation metrics.} We utilized LiDM's \cite{lidm} and LidarDM's \cite{lidardm} evaluation scripts for metrics. There are differences in implementations of JSD, LidarDM uses Maximum Mean Discrepancy, and LiDM uses Minimum Matching Distance (see Sec. \ref{sec:quantitative} for more details). Both MMDs are in units of $10^{-4}$. Lower is better for all metrics. $\fboxsep=0pt\fbox{\color{gold}\rule{2.5mm}{2.5mm}}$ best, $\fboxsep=0pt\fbox{\color{silver}\rule{2.5mm}{2.5mm}}$ second best, $\fboxsep=0pt\fbox{\color{bronze}\rule{2.5mm}{2.5mm}}$ third best.}
 \vspace{2mm}
 \begin{tabular}{lccccccc}
 \toprule
 & \multicolumn{5}{c}{LiDM~\cite{lidm}} & \multicolumn{2}{c}{LidarDM~\cite{lidardm}} \\
 \cmidrule(lr){2-6} \cmidrule(lr){7-8}
 Method & FRD & FSVD & FPVD & JSD & MMD & JSD & MMD \\
 \midrule
 LiDARGen~\cite{lidargen} & \cellcolor{gold}22.9 & 77.8 & 67.2 & \cellcolor{bronze}0.112 & 3.03 & \cellcolor{bronze}0.123 & 2.64 \\ 
 UltraLiDAR$^\dagger$~\cite{ultralidar} & -- & -- & -- & -- & -- & 0.132 & \cellcolor{silver}0.97 \\
 LiDM$^\ddagger$~\cite{lidm} & \cellcolor{silver}32.8 & \cellcolor{gold}19.3 & \cellcolor{silver}22.3 & 0.199 & 3.22 & 0.190 & 4.66 \\ 
 R2Flow~\cite{r2flow} & 49.1 & \cellcolor{bronze}30.6 & \cellcolor{bronze}30.9 & \cellcolor{gold}0.104 & \cellcolor{gold}2.32 & 0.147 & 3.32 \\
 LidarDM~\cite{lidardm} & 61.7 & 42.3 & 37.1 & 0.159 & \cellcolor{silver}2.44 & \cellcolor{silver}0.119 & \cellcolor{bronze}1.67 \\
 \midrule
 LidarCity (Ours) & \cellcolor{bronze}35.4 & \cellcolor{silver}20.9 & \cellcolor{gold}18.6 & \cellcolor{silver}0.108 & \cellcolor{bronze}2.57 & \cellcolor{gold}0.079 & \cellcolor{gold}0.75\\
 \bottomrule
 \end{tabular}
 \label{tab:kitti_uncond_metrics}
 \vspace{-3mm}
\end{table}
\begin{table}[t]
\setlength{\tabcolsep}{1.5pt}
\footnotesize\centering
\vspace{2mm}
\begin{tabular}{@{}lccccc@{}}
\toprule
Method &
\shortstack{Sampling\\steps} &
JSD ($\downarrow$) &
MMD ($\downarrow$) &
ICP Avg. ($\downarrow$) &
FPS ($\uparrow$) \\
\midrule
LiDARCrafter~\cite{liang2026lidarcrafter} & 256 & 0.065 & 14.13 & 0.120 & 0.127 \\
LaGen$^*$~\cite{zhou2025lagen} & 35 & 0.075 & 19.19 & \cellcolor{bronze}0.071 & 0.402 \\
Sensor2Sensor$^*$~\cite{wang2026sensor2sensor} & 35 & \cellcolor{silver}0.047 & \cellcolor{silver}5.210 & 0.081 & \cellcolor{bronze}0.421 \\
LidarVerse~\cite{che2026lidarverse} & 4 & \cellcolor{gold}0.046 & \cellcolor{gold}4.390 & \cellcolor{silver}0.068 & \cellcolor{silver}11.18 \\

\textbf{Ours} & N/A & \cellcolor{bronze}0.0577 & \cellcolor{bronze}9.87 & \cellcolor{gold}0.0062 & \cellcolor{gold}22 \\
\bottomrule
\end{tabular}
\caption{Quantitative comparison for HD-map-conditioned and interactive action-conditioned generation. $^*$ denotes LidarVerse's re-implementation. ($\fboxsep=0pt\fbox{\color{gold}\rule{2.5mm}{2.5mm}}$ best, $\fboxsep=0pt\fbox{\color{silver}\rule{2.5mm}{2.5mm}}$ second best, $\fboxsep=0pt\fbox{\color{bronze}\rule{2.5mm}{2.5mm}}$ third best.) We rely on the numbers reported by \cite{che2026lidarverse}. We evaluate our method with R2Flow's \cite{r2flow} evaluation script, which the authors of \cite{che2026lidarverse} reported to have used.}
\label{tab:conditional_gen}
\vspace{-3mm}
\end{table}

\begin{figure*}[t]
  \centering
  \includegraphics[width=\textwidth]{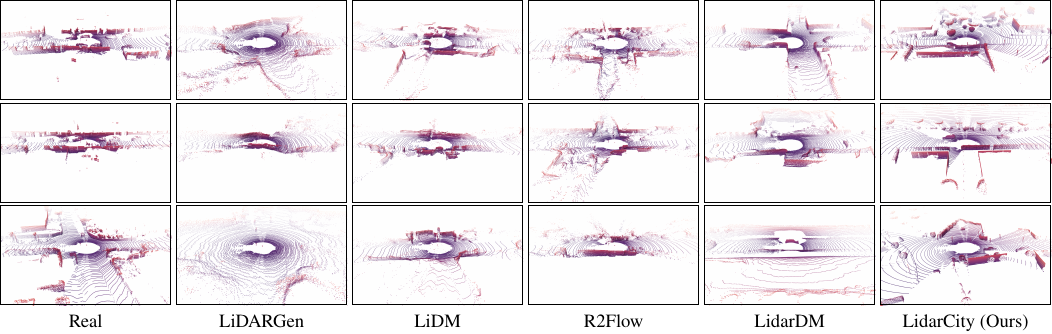}
  \caption{\textbf{Unmatched real KITTI-360 scans vs. unconditional samples,} colored by height. LiDM was trained with a random rotation augmentation, so we manually align the car heading to match the other samples in this visualization. Range image-centric generation approaches struggle with generating straight walls and detailed geometry at long ranges. LidarDM succeeds in coarse details but has limited fidelity in small objects, such as trees. In contrast, LidarCity succeeds in creating sharp details of distant small objects and accurate walls. }
  \label{fig:uncond}
\end{figure*}

\subsection{Dynamic Objects}\label{sec:dynamic_objects}

We follow LidarDM \cite{lidardm} and use a dynamic asset bank $\mathcal{A}_{\mathrm{dyn}}$ created with off-the-shelf generative models. Unlike LidarDM, we retain colored surface textures. For vehicle generation, we use GET3D \cite{get3d}. For pedestrian generation, we use AvatarCLIP \cite{avatarclip}, which we animate using Mixamo \cite{mixamo}. 

\subsection{Raycasting}\label{sec:raydrop}

Once the 4D scene is composed, we place a virtual LiDAR sensor within the scene and perform raycasting with Open3D \cite{open3d}. We simulate ray drop by applying a learned ego vehicle mask. Alternatively, a raydrop network similar to \cite{lidardm} can be used.

\section{EXPERIMENTS}

\subsection{Setup}

KITTI-360 \cite{kitti360} is composed of one region, Karlsruhe, for which we tune procedural generation. For the Waymo Open Perception dataset \cite{waymo}, we tune only the San Francisco and Phoenix regions. We do not reconstruct the sequences labeled as 'other' since they can come from a variety of places including Detroit and Mountain View (one strategy could be to use visual place recognition, but we leave this as outside of the scope of this work). For each of the three regions, we use \emph{4 sequences} to collect assets, 2 additional sequences during procedural generation tuning, and 4 sequences as validation for procedural generation. In total we use 10 sequences per region. This amounts to 3.3\% of the KITTI-360 dataset and 1.7\%  of the Waymo Open Perception. The sequences we use are randomly chosen. 

\subsection{LLM Pricing} We utilize Claude Opus 5.5 agents on High effort for all harness steps. Averaged over the twelve reconstructions we performed (four sequences over three regions), a reconstruction processes 60.5M tokens: 59.7M are cached re-reads, 0.55M are written to the cache, and 0.22M are generated by the model. At the listed API pricing, this is \$19.02 per reconstructed sequence. On average, a procedural generator for a new region takes \$106.54 to create. Since the process is stochastic, the agent can produce models with varying results. Results can be improved with subsequent prompting.

\subsection{Unconditional KITTI-360}\label{sec:uncond}\label{sec:kitti360}\label{sec:quantitative}

\subsubsection{Setup}
We use LidarGen's KITTI-360 split. For all evaluations we use the same set of $\sim$2000 scans generated from each algorithm. 

\subsubsection{Quantitative}
We evaluate unconditional generation on KITTI-360 with Jensen Shannon Divergence (JSD) and Maximum Mean Discrepancy (MMD) following LidarDM's \cite{lidardm} evaluation protocol and scripts. We also evaluate using LiDM's \cite{lidm} evaluation protocol. From LiDM's evaluation we report three Fr\'echet distances, FRD, FSVD, and FPVD, computed in the feature spaces of RangeNet++, MinkowskiNet, and SPVCNN respectively; and Jensen Shannon Divergence (JSD) and Minimum Matching Distance (MMD). For the LiDM evaluation, we project our data points onto a 64x1024 grid and then unproject back. For the LidarDM evaluations we use our raw scans. 

\subsubsection{Qualitative} We show our rendered unconditional KITTI-360 LiDAR scans along with scans from other methods in Fig. \ref{fig:uncond}.

\subsection{Conditional Waymo}\label{sec:waymoJ}

\subsubsection{Setup} We utilize Waymo's standard train / validation split for evaluating metrics. We procedurally generate a 3D environment for each of the 202 val sequences. We create a synthetic LiDAR scan for each frame within each sequence. 

\subsubsection{Quantitative} Our results are shown in Table \ref{tab:conditional_gen}. We rely on R2Flow's evaluation script for the JSD and MMD metrics (which the authors of \cite{che2026lidarverse} report to have used). We also measure the consistency between frames using average per-point point-to-plane ICP energy (ICP Avg.) using LidarDM's evaluation script. We achieve the third best statistical distribution scores (MMD and JSD) among SoTA models, showing competitive performance. We achieve the best temporal consistency and performance thanks to our mesh-based representation.

\section{CONCLUSIONS}

We presented LidarCity, an approach that uses LLM agents to perform inverse procedural modeling of self-driving environments for LiDAR generation. During inference, our approach does not require using neural networks or LLM agents. LidarCity achieves competitive LiDAR generation results qualitatively and qualitatively. Our approach uses less than 4\% of the data used by generative methods to tune a procedural model, achieves 2x faster inference speed, and is low-cost to develop by requiring only access to a LLM agent inference.

\section*{ACKNOWLEDGMENT}

This research was supported by computing resources provided by the Yandex School of Data Analysis.

\bibliographystyle{IEEEtran}
\bibliography{references}

\end{document}